\documentclass{article}
\usepackage[letterpaper,textwidth=5.5in,textheight=9in,centering]{geometry}
\usepackage[T1]{fontenc}
\usepackage{times}
\usepackage{needspace}
\usepackage[authoryear,round]{natbib}
\setcitestyle{citesep={;},aysep={,},yysep={;}}
\date{}

\usepackage{amsmath,amsfonts,bm}

\def\eqref#1{equation~\ref{#1}}

\def\1{\bm{1}}

\DeclareMathAlphabet{\mathsfit}{\encodingdefault}{\sfdefault}{m}{sl}
\SetMathAlphabet{\mathsfit}{bold}{\encodingdefault}{\sfdefault}{bx}{n}

\usepackage{amsmath,amsfonts,amssymb}
\usepackage{amsthm}
\usepackage{algorithm}
\usepackage{algorithmic}
\usepackage{array}
\usepackage{multirow}
\usepackage{booktabs}
\usepackage{textcomp}
\usepackage{url}
\usepackage{verbatim}
\usepackage{graphicx}
\graphicspath{{./}{./figs/}}
\usepackage{subfig}
\usepackage{float}
\usepackage{xcolor}
\definecolor{softred}{HTML}{D86C6C}
\definecolor{neutralgray}{HTML}{A0A0A0}
\definecolor{softorange}{HTML}{D8A56C}
\definecolor{softblue}{HTML}{6CA3D8}
\definecolor{softgreen}{HTML}{6CD8A1}
\usepackage{tikz}
\usetikzlibrary{trees,positioning}
\usepackage{hyperref}
\hypersetup{
  colorlinks=false,
  linkcolor=black,
  anchorcolor=black,
  citecolor=black,
  pdfborder={0 0 0}
}

\newcommand{\tableformat}{%
  \fontsize{7.2pt}{8.6pt}\selectfont
  \renewcommand{\arraystretch}{1.1}%
  \setlength{\tabcolsep}{0.5pt}%
}

\theoremstyle{plain}

\title{Learning to Select Nodes in Branch-and-Bound via Tree-Aware Contrastive Learning}

\author{\parbox{\dimexpr\textwidth-2\tabcolsep\relax}{\centering
Tengfei Liu$^{1}$ \quad Jinrun Liu$^{1}$ \quad Bai Yan$^{2}$\\[0.4ex]
Yuhui Shi$^{1}$ \quad Qi Zhao$^{1}$\thanks{Corresponding author: Qi Zhao (\texttt{zhaoq@sustech.edu.cn}).}\\[1ex]
\small $^{1}$Department of Computer Science and Engineering\\
\small Southern University of Science and Technology, Shenzhen, China\\[0.4ex]
\small $^{2}$School of Computer Science and Technology\\
\small Dongguan University of Technology, Dongguan, China\\[0.7ex]
\small\texttt{\{12332470,12432683\}@mail.sustech.edu.cn}\\
\small\texttt{yanbai@dgut.edu.cn} \quad
\small\texttt{\{shiyh,zhaoq\}@sustech.edu.cn}
}}

\begin{document}

\maketitle

\begin{abstract}
Branch-and-bound (BnB) search is inherently hierarchical, yet learning to select its next node remains largely based on node preferences or tree-wide state representations. The central challenge is to turn this hierarchy into decision-relevant supervision. We introduce TreeCL, a contrastive framework that derives node-selection preferences from optimal-path consistency: if a reference optimum remains feasible at a node, it remains feasible at every ancestor. For competing nodes, their lowest common ancestor identifies the shared search context and anchors a contrast between branches that retain or exclude the reference optimum. This converts a structural property of BnB into an ancestor-conditioned selection rule, without requiring the reference solution at inference. Label-preserving branching-sequence augmentation further expands supervision from limited oracle trajectories. Experiments across five families of mixed-integer linear programming problems show significant gains in search efficiency over the evaluated learning-based baselines, transfer to larger instances, and fewer explored nodes on real-world instances.
\end{abstract}


\section{Introduction} 
Mixed integer linear programming (MILP) is a fundamental formulation for NP-hard optimization \citep{floudas2005mixed,ren2010milp,paschos2014applications}. Branch and bound (BnB) \citep{land1960automatic} is a dominant algorithmic framework for MILPs. It conducts a tree-based search that recursively decomposes the original problem  into subproblems and prunes suboptimal regions. Node selection is crucial in BnB, as it shapes the search trajectory and affects efficiency by prioritizing promising subproblems \citep{achterberg2007constraint}.

Traditional BnB node selection approaches are heuristic-based, relying on problem features like lower bounds and feasibility \citep{achterberg2008constraint}. They are fast and easy to implement, but may lead to suboptimal search trajectories due to greedy decisions and lack generalization due to the reliance on specific features. Learning-based approaches, e.g., imitation learning \citep{he2014learning,song2018learning,labassi2022learning} and reinforcement learning \citep{mattick2023reinforcement,zhanglearning}, aim to address these issues by learning expert trajectories or environment feedback from a distribution of target problem instances \citep{bengio2021machine}. Among the latter, \citet{mattick2023reinforcement} learn a policy over active nodes from a graph representation of the search tree, while \citet{zhanglearning} use a tripartite graph to encode tree-wide information for node selection. They are particularly effective when a priori computational resources allow offline training, which in turn enables online inference on many problem instances from the target domain.

However, a central challenge remains: learning node preferences that respect the hierarchical structure of BnB. This challenge has two aspects.
First, a candidate's relevance depends on the branching decisions inherited from its ancestors. Node-wise scoring leaves this dependence implicit. DeepBound \citep{liu2026deepbound} learns pairwise preferences between nodes on and off a reference optimal path through cross-node feature fusion, but does not condition the comparison on the candidates' shared ancestor. Thus, even a direct comparison between nodes need not capture the structural context in which their search paths diverge.
Second, absolute cues such as node depth and bound values can change with instance scale and structure. Policies that rely on these cues may therefore transfer poorly to larger instances. This motivates learning from relations that remain valid across BnB search trees.

To address these challenges, we propose \emph{TreeCL}, a contrastive node-selection framework grounded in optimal-path consistency. During training, TreeCL contrasts on-path and off-path candidates relative to their lowest common ancestor. The resulting ancestor-conditioned similarity directly implements node comparison at inference, without requiring a reference optimal solution. We further augment branching sequences while preserving optimal-path labels to improve sample efficiency. Our contributions are:
\begin{itemize}
\item \textbf{Tree-structured supervision from optimal-path consistency.}
We identify optimal-path consistency: because branching constraints monotonically refine feasible regions, any ancestor of a node containing a reference optimum must also contain that optimum. This property turns ancestor--descendant relations into tree-structured supervision. It ties node preference to ancestral context rather than isolated, scale-dependent cues.

\item \textbf{Contrastive learning for structure-aware node selection.}
We reformulate node selection as learning compatibility between a candidate and its ancestral context, rather than an isolated score. Using the lowest common ancestor (LCA) as an anchor, InfoNCE pulls an on-path node closer and pushes an off-path node away. The resulting similarity defines a structure-aware selection criterion.

\item \textbf{Label-preserving augmentation for sample-efficient learning.}
We perturb recorded branching sequences while preserving whether the reference optimum remains feasible. Alternative branch variables and label-consistent directions yield additional contrastive triplets from existing oracle trajectories, without a separate solver run for each synthetic triplet. This enriches structural supervision when expert data are limited.
\end{itemize}

We validate TreeCL on MILP benchmark problems. Experiments show that it significantly reduces the number of explored nodes and improves solving time compared with strong baselines, and transfers more robustly to larger instances. On real-world problems, it solves more CORLAT instances and explores fewer nodes than the evaluated learning-based baselines. Moreover, the data augmentation ensures strong performance under limited expert supervision.

The remainder of the paper is organized as follows. Section~\ref{sec_background} reviews related work. Section~\ref{method} describes the proposed method. Section~\ref{sec_experiment} presents experimental results. Section~\ref{sec_conclusion} concludes the paper.

\section{Background and Related Work}\label{sec_background}
\subsection{Mixed Integer Linear Programming}
MILP refers to an optimization problem with a linear objective and linear constraints, where some variables are required to be integers and others are continuous. The standard form is
\begin{equation} \label{eq:milp}
\begin{aligned}
\min & \quad \mathbf{c}^T \mathbf{x}, \\
{\rm s.t.} & \quad \mathbf{A}\mathbf{x} \le \mathbf{b}, \\
& \quad x_i \in \mathbb{Z}, i \in I,\quad x_j \in \mathbb{R}, j \notin I,
\end{aligned}
\end{equation}
where $\mathbf{x} \in \mathbb{R}^n$ denotes decision variables, and $\mathbf{A} \in \mathbb{R}^{m\times n}$, $\mathbf{b}\in\mathbb{R}^m$ define the constraints.

\subsection{Branch and Bound and Its Node Selection}
BnB \citep{land1960automatic} is a tree-based framework for solving MILPs. It recursively decomposes the problem into subproblems, with each node representing a subproblem defined by additional bound constraints. Branching creates child nodes by imposing disjoint bounds on a fractional variable, and the algorithm proceeds by branching, node selection, and pruning.

Traditional BnB node selection approaches are heuristic-based, relying on handcrafted rules derived from problem features. Common strategies include best estimate search \citep{benichou1971experiments,forrest1974practical}, best first search \citep{hart1968formal,achterberg2007constraint}, and depth first search \citep{dakin1965tree}. While these rules are simple and computationally efficient, they often yield suboptimal trajectories due to their greedy nature and generalize poorly across problem instances.

Learning-based node selectors are trained from expert decisions or solver feedback; a broader review is given by \citet{scavuzzo2024survey}. \citet{he2014learning} used DAGGER \citep{ross2011reduction} to imitate a diving oracle. \citet{song2018learning} used retrospective imitation to learn preferences along search paths. \citet{yilmaz2021study} learned which child to explore during SCIP plunging and studied both heuristic and exact search. Building on the bipartite MILP representation of \citet{gasse2019exact}, \citet{labassi2022learning} used a GNN for pairwise node comparison.

Other approaches guide node selection through predicted solutions or learn multiple solver decisions jointly. \citet{khalil2022mipgnn} predicted variable biases from near-optimal solutions and used them to guide node selection and warm starts. \citet{canturk2024scalable} extended this approach with uncertainty-guided node selection and primal heuristics. \citet{du2025learning} jointly learned node and branching-variable selection. For TSP, \citet{sciandra2026graph} used graph-convolutional scores to guide both decisions. \citet{liu2024dso4ns} instead learned symbolic node-selection rules that support interpretable, inexpensive inference.

Recent reinforcement-learning methods represent the search tree directly. \citet{mattick2023reinforcement} encoded it as a directed graph and learned a policy over active leaves. \citet{zhanglearning} used a tripartite graph to represent tree-wide information and trained a node-selection policy with delayed search feedback.

DeepBound \citep{liu2026deepbound} also uses optimal-path labels. It pairs oracle and non-oracle nodes and learns their preferences through cross-node feature fusion. TreeCL conditions the comparison on the candidates' lowest common ancestor and learns candidate-to-ancestor compatibility through a contrastive objective.

\subsection{Related Work on Contrastive Learning} \label{sec_work_constractive}
Self-supervised learning has emerged as a powerful paradigm for representation learning, where models are trained on automatically constructed pretext tasks without requiring manual labels \citep{jing2020self}. Among various self-supervised learning approaches, contrastive learning has achieved remarkable success in visual understanding \citep{he2020momentum, chen2020simple, yang2023online} and graph representation learning \citep{you2020graph,tong2021directed,wang2022molecular}. By contrasting positive (semantically similar) and negative (dissimilar) pairs, it induces representations where similar items are pulled together and dissimilar ones pushed apart.

Recent works have explored contrastive learning in optimization. \citet{mulamba2020contrastive} introduced a contrastive loss in decision-focused learning for combinatorial problems with uncertain inputs. The optimal and non-optimal solutions were treated as positives and negatives, respectively. \citet{duan2022augment} employed contrastive pretraining to Boolean satisfiability, inspired by its success in computer vision. \citet{huang2023searching} integrated contrastive learning with large neighborhood search, identifying near-optimal solutions as positive to guide neighborhood prediction.

Existing contrastive methods for combinatorial optimization construct positive and negative samples from solution quality, instance augmentations, or search neighborhoods \citep{mulamba2020contrastive,duan2022augment,huang2023searching}. They do not target the ancestry of competing BnB nodes. Existing node selectors use optimal-path labels, direct pairwise preferences, or global tree representations, but do not condition a contrastive objective on the candidates' shared ancestor. TreeCL uses optimal-path consistency to construct such supervision and learns an ancestor-conditioned rule for node comparison.

\section{TreeCL} \label{method}
\begin{figure}[!t]
\centering
\includegraphics[width=5in]{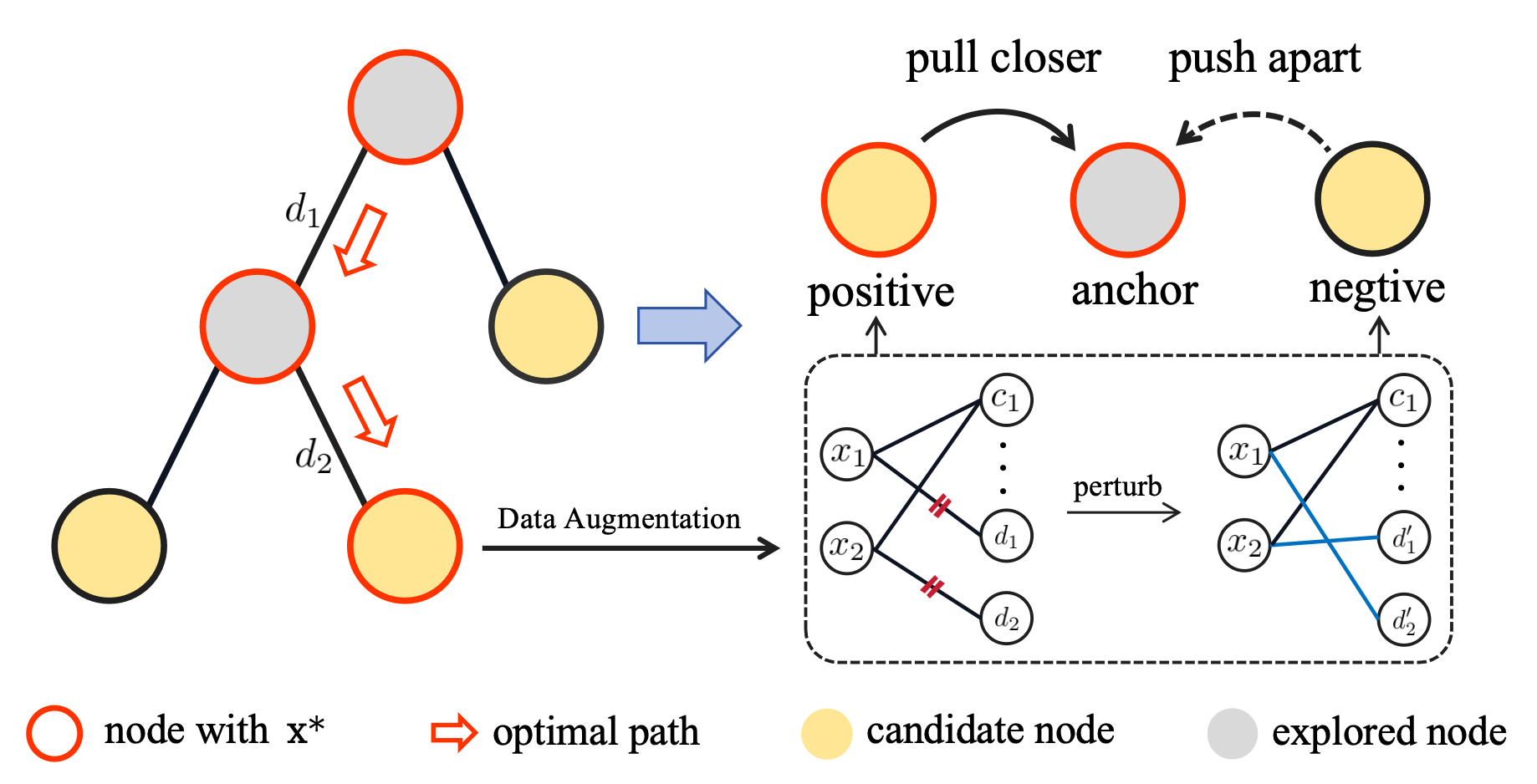}
\caption{Overview of TreeCL. A reference optimal solution $x^\star$ induces optimal-path consistency in the BnB tree, based on which TreeCL builds LCA-anchored contrastive pairs and performs node selection with augmented structural supervision.}
\label{fig1}
\end{figure}

The BnB tree is more than a representation of solver state: its ancestry encodes a monotone relationship between search regions. TreeCL turns this relationship into supervision for node selection and learns preferences from where competing branches diverge. Figure~\ref{fig1} illustrates the resulting framework.
\subsection{Tree-Structured Supervision via Optimal-Path Consistency}\label{eq:OPC}
We use a simple structural property of BnB to derive supervision. Along a root-to-leaf path, branching constraints monotonically refine the feasible region. Let $\mathcal{F}_{v}$ denote the feasible region of node $v$, and let $\mathbf{x}^\star$ be a globally optimal solution. If $\mathbf{x}^\star \in \mathcal{F}_{v}$ for a descendant node $v$, then for any ancestor node $v^{\mathrm{anc}}$ on the path to $v$, we also have $\mathbf{x}^\star \in \mathcal{F}_{v^{\mathrm{anc}}}$. We refer to this property as \emph{optimal-path consistency}.

Optimal-path consistency suggests a relational training signal. Consider an ancestor node $v^{\mathrm{anc}}$ and a set of candidate nodes generated in its subtree. Nodes whose feasible regions contain the reference optimum should be more compatible with $v^{\mathrm{anc}}$ than nodes that exclude it. This motivates learning a similarity function $H$ such that a compatible pair $(v^{\mathrm{anc}}, v^+)$ has higher similarity than an incompatible pair $(v^{\mathrm{anc}}, v^-)$.

Formally, we define a binary label $y_{\mathbf{x}^\star}(v)\in\{0,1\}$, where $y_{\mathbf{x}^\star}(v)=1$ if $\mathbf{x}^\star\in\mathcal{F}_v$ and $0$ otherwise. Thus, on-path and off-path labels refer to this reference solution; an off-path node may contain a different optimal solution. For each anchor ancestor $v^{\mathrm{anc}}$, we sample a positive node $v^+$ with $y_{\mathbf{x}^\star}(v^+)=1$ and a negative node $v^-$ with $y_{\mathbf{x}^\star}(v^-)=0$. The training objective encourages
\begin{equation}\label{eq:h-sim}
H\!\left(v^{\mathrm{anc}}, v^+\right) \;>\; H\!\left(v^{\mathrm{anc}}, v^-\right),
\end{equation}
where $H(\cdot,\cdot)$ is a similarity function defined on learned embeddings.
Note that a MILP instance may have multiple globally optimal solutions. In this work, we use as reference a single optimal solution $x^\star$ returned by SCIP in the first solve. Node labels are then defined with respect to this reference solution, rather than by enumerating all optima. This keeps offline annotation tractable and maintains a fair supervision budget across methods.

\subsection{Implement Tree-Structured Supervision with Contrastive Learning}
Contrastive learning is well suited for learning similarity functions, making it a natural choice for learning $H$ in \eqref{eq:h-sim}. In our setting, a candidate and its ancestor form a \textit{positive} pair if the candidate contains the reference optimum, and a \textit{negative} pair if it excludes that solution. The model is trained to assign higher similarity to pairs on the reference optimal path.

\subsubsection{Data Collection} \label{sec_data_collection}
Like other learning-based node selection models, our model is trained offline on a distribution of target problem instances and deployed online to solve new instances from the target domain. Thus, we begin by collecting training data.
Specifically, data collection requires solving each MILP twice, i.e., first to obtain a reference optimal solution, and then to simulate a guided BnB traversal to identify nodes containing that solution. For each branching step $t$ of each instance, we construct data points using a diving oracle. Each data point is a triplet \((v_t^+, v_t^{-,k}, (v_t^{-,k})^{\text{anc}})\), $k=1,2,\cdots,|\mathcal{V}_t|-1$. Here, \(\mathcal{V}_t\) denotes the candidate node set at \(t\); \(v_t^+ \in \mathcal{V}_t\) is a positive candidate node containing the reference solution; \(v_t^{-,k} \in \mathcal{V}_t \setminus \{v_t^+\}\) is the $k$th negative node excluding it; \((v_t^{-,k})^{\text{anc}}\) is the lowest common ancestor of \(v_t^+\) and \(v_t^{-,k}\) in the BnB tree. The lowest common ancestor is not necessarily their immediate parent, although it may coincide with one in special cases. We use the lowest common ancestor instead of the root as the anchor, as it provides a more localized context that better preserves the branching path relevant to the contrast.



\subsubsection{Data Augmentation} \label{sec_data_augmentation}
We augment recorded oracle comparisons by perturbing the branching sequences below their lowest common ancestor. At each step, an alternative variable is sampled from the recorded LP branching candidates. Branch directions on the positive path are chosen to retain the reference optimum. The first divergent decision on the negative path takes the opposite branch, ensuring that the reference optimum is excluded. We construct each augmented graph by copying the ancestor graph and updating the affected variable-bound features. This generates additional labeled training triplets from the recorded traversal without a separate solver run for each synthetic triplet.

\subsubsection{Model Architecture} \label{model}
Following prior work \citet{gasse2019exact,labassi2022learning,scavuzzo2022learning}, we represent each BnB subproblem as a bipartite graph of variables and constraints, with coefficient-weighted edges. Variable features encode types, objective coefficients, and bounds; constraint features encode senses and right-hand sides. Multi-layer perceptrons (MLPs) embed these features, a three-layer bipartite GNN propagates them, and mean pooling over variable embeddings yields the node representation. Feature definitions and GNN update rules are detailed in Appendix~\ref{app_model}.
\subsubsection{Training}
To align the node embeddings with the tree-structured optimality signal in the BnB process, we adopt a contrastive learning objective. Each node is encoded by a bipartite graph encoder $\phi_\theta$ to obtain its embedding $\mathbf{v}_{\text{avg}}$. The similarity between two nodes $v_a$ and $v_b$ with graph representations $G_a$ and $G_b$ is then defined via cosine:
\begin{equation} \label{eq:similarity}
H(v_a, v_b) = \text{cos\_sim}(\phi_\theta(G_a), \phi_\theta(G_b))= \frac{ \mathbf{v}_{\text{avg},a}^\top \mathbf{v}_{\text{avg},b} }
{ \| \mathbf{v}_{\text{avg},a} \| \, \| \mathbf{v}_{\text{avg},b} \| }.
\end{equation}
We use a two-candidate InfoNCE objective \citep{oord2018representation} to learn $H$ from the triplets constructed in Sections~\ref{sec_data_collection} and~\ref{sec_data_augmentation}. Let $\mathcal{D}$ denote the training set. The loss is
\begin{equation}\label{eq:infoNCE}
\mathcal{L}(\theta) = \frac{-1}{|\mathcal{D}|} \sum_{(v^+,v^-,v^{\text{anc}}) \in \mathcal{D}} \log \quad \frac{\exp \left(H(v^{\text{anc}},v^+) / \tau \right)} {\exp \left(H(v^{\text{anc}}, v^+) / \tau \right) + \exp \left(H(v^{\text{anc}}, v^-) / \tau \right)}.
\end{equation}
where $v^+$ contains the reference optimal solution $\mathbf{x}^\star$, $v^-$ excludes it, $v^{\text{anc}}$ is their lowest common ancestor in the BnB tree, and $\tau$ is a temperature hyperparameter. The triplets are constructed as described in Section~\ref{sec_data_collection}.

The loss directly matches the desired pairwise preference. For one triplet, define the score margin $\Delta=H(v^{\text{anc}},v^+)-H(v^{\text{anc}},v^-)$. Its contribution to \eqref{eq:infoNCE} is $\ell(\Delta)=\log(1+\exp(-\Delta/\tau))$. Since $\tau>0$,
\begin{equation}
\frac{d\ell}{d\Delta}=-\frac{1}{\tau\bigl(1+\exp(\Delta/\tau)\bigr)}<0.
\end{equation}
Thus, increasing the positive-minus-negative similarity relative to their common ancestor strictly decreases the loss. This establishes the alignment between the training objective and the node comparator, without assuming that the learned, parameterized similarity recovers an optimal ranking.

\section{Experiments}\label{sec_experiment}
\subsection{Setup}
\subsubsection{Benchmarks}
We evaluate TreeCL on three MILP benchmarks: fixed charge multicommodity network flow (FCMCNF) \citep{hewitt2010combining}, maximum satisfiability (MAXSAT) \citep{ansotegui2017wpm3}, and generalized independent set (GISP) \citep{colombi2017generalized}. Each has in-distribution test instances and larger transfer instances. We also evaluate on the real-world CORLAT \citep{gomes2008connections} and MIK \citep{atamturk2003facets} datasets. Instance generation, sizes, and dataset statistics are given in Appendix~\ref{app_benchmarks}.
\subsubsection{Baselines}
We compare against the following baselines:
\begin{itemize}
    \item Oracle: an expert diving policy constructed by first solving the MILP to obtain the optimal solution and then, during the BnB process, always selecting the active node whose feasible region contains this optimal solution.
    \item Estimate: the widely used heuristic based on best estimate search.
    \item SCIP \cite{gamrath2020scip}: SCIP's default node selection, which augments Estimate with a diving heuristic.
    \item SVM \cite{he2014learning}: an imitation learning method based on the support vector machine.
    \item RankNet \cite{song2018learning}: a MLP trained with pairwise ranking loss.
    \item L2C \cite{labassi2022learning}: a GNN-based pairwise node-selection method.
\end{itemize}
TRGNN \citep{zhanglearning} and DeepBound \citep{liu2026deepbound} are closely related node-selection methods but are not included in our quantitative comparison. We could not locate author-released implementations, and their reported results use different solver configurations or benchmark families; we therefore avoid comparisons across incompatible experimental settings.

\subsubsection{Metrics}
We report the following evaluation metrics \cite{labassi2022learning,zhang2024towards}:
\begin{itemize}
    \item Time: total solving time in seconds.
    \item Nodes: number of nodes in the final BnB tree.
    \item Wins: A ``win'' is counted for a method on a given instance if it achieves the smallest solving time among all compared methods.
    \item Solved: number of instances solved with time limit of 3600 seconds.
\end{itemize}
Time and Nodes are averaged using the shifted geometric mean with a shift of 1, following the common MILP evaluation practice. For unsolved instances, we take SCIP's final node count and time to include them in the averaged metrics.

\subsubsection{Implementation} \label{sec:train}
\textbf{Training.}
We generate 1000 instances per benchmark for training. This results in 16285, 41299, and 42511 training triplets for FCMCNF, MAXSAT, and GISP, respectively. To report imitation accuracy after training, we generate 100 held-out test instances per benchmark, yielding 3019, 4868, and 5236 test triplets, respectively. We use a separate set of 50 in-distribution test instances and 50 larger transfer instances per benchmark to evaluate solver performance and generalization. No validation set is used for model selection.

For the real-world datasets, we use 1,000 CORLAT instances for training, 100 held-out instances for testing imitation accuracy, and a separate 50 instances for testing solver performance. For MIK, we use 72 of the 90 instances for training and reserve the remaining 18 for testing. The CORLAT and MIK training sets contain 143,593 and 6,578 samples, respectively.

In TreeCL, each of the three MLP blocks consists of a LayerNorm, a linear layer, and a ReLU activation; the GCN is three-layer and the activation $\sigma$ is also ReLU. The temperature \(\tau\) in \eqref{eq:infoNCE} is set to 0.07, following the default setting in \cite{he2020momentum}. We report sensitivity to this choice in Table~\ref{tab:results_temperature}. The model is trained using Adam \cite{diederik2014adam} with a batch size of 64 and a learning rate of \(5 \times 10^{-3}\). For the augmentation strategy in Section~\ref{sec_data_augmentation}, recorded branching candidates and the reference solution determine the synthetic variable-bound features and their labels. We test two variants of our model: (i) TreeCL, trained on the full dataset generated, and (ii) TreeCL-aug, trained with only 10\% of the original data and 90\% synthetic data generated via the data augmentation strategy to assess the effectiveness of the augmentation. SVM, RankNet, and L2C are faithfully reproduced using the code from \cite{labassi2022learning}, without additional tuning or modification. All methods are implemented in SCIP 7.0.3 with default parameters. The experiments are conducted on a workstation equipped with an Intel(R) Xeon(R) Gold 6348 CPU @ 2.60GHz and a single NVIDIA GeForce RTX 3090 GPU. Model training is performed on the GPU, while inference is executed on a single CPU thread with a fixed random seed to ensure reproducibility.

\textbf{Inference.}
We use the learned similarity function \(H\) to define a node comparison strategy for BnB. Specifically, our model replaces SCIP's \cite{gamrath2020scip} default \texttt{NODECOMP} function, which compares two candidate nodes. Since ranking all candidates at each selection step is computationally expensive, SCIP maintains a priority queue of candidates. When new nodes are created, they are inserted into the queue based on \texttt{NODECOMP}'s pair-wise comparison outcome. The \texttt{NODESELECT} function then selects the next node to explore according to the queue.
We redefine \texttt{NODECOMP} using our model as
\begin{equation}
\texttt{NODECOMP}(v_a, v_b, v^{\text{anc}}) =
\begin{cases}
-1 & \text{if } H(v_a, v^{\text{anc}}) > H(v_b, v^{\text{anc}}); \\
1 & \text{if } H(v_b, v^{\text{anc}}) > H(v_a, v^{\text{anc}}); \\
0 & \text{otherwise},
\end{cases}
\end{equation}
where \(v_a\) and \(v_b\) are candidate nodes and \(v^{\text{anc}}\) is their lowest common ancestor. The returned value follows SCIP's convention, i.e., $-1$ prefers $v_a$, $1$ prefers $v_b$, and $0$ indicates no preference. This allows integrating tree-aware contrastive node selection into existing solvers with minimal overhead. The code will be publicly released upon acceptance.

\subsection{In-Distribution Results}
We compare the proposed TreeCL against baselines across the three benchmarks to evaluate its effectiveness and efficiency. Bold numbers in tables denote the best results (except Oracle).

Table~\ref{tab:results_test} shows that TreeCL leads the evaluated non-oracle methods on FCMCNF and MAXSAT in solve time, explored nodes, and wins. On GISP, it matches SCIP's mean solve time and records the most wins among learning-based methods, although SCIP wins more instances and SVM explores slightly fewer nodes.
\begin{table*}[t]
\centering
\caption{Comparison of TreeCL with baselines on the standard test data.}
\label{tab:results_test}
\tableformat
\begin{tabular*}{\textwidth}{@{\extracolsep{\fill}}l ccc ccc ccc@{}}
\hline
\multirow{2}{*}{Methods} & \multicolumn{3}{c}{FCMCNF} & \multicolumn{3}{c}{MAXSAT} & \multicolumn{3}{c}{GISP} \\
\cline{2-10}  
& Time (s) & Nodes & Wins & Time (s) & Nodes & Wins & Time (s) & Nodes & Wins \\
\hline
Oracle     & 3.38 $\pm$ 1.42 & 14.99 $\pm$ 4.13 & - & 5.28 $\pm$ 1.72 & 102.16 $\pm$ 2.48 & - & 3.68 $\pm$ 1.25 & 98.00 $\pm$ 3.29 & - \\
Estimate   & 3.60 $\pm$ 1.48 & 21.40 $\pm$ 5.32 & 8 & 6.87 $\pm$ 1.69 & 176.58 $\pm$ 2.33 & 3 & 4.02 $\pm$ 1.25 & 218.06 $\pm$ 2.47 & 6 \\
SCIP       & 4.04 $\pm$ 1.44 & 40.74 $\pm$ 4.57 & 11 & 7.99 $\pm$ 1.48 & 147.09 $\pm$ 1.96 & 2 & \textbf{3.82 $\pm$ 1.19} & 184.27 $\pm$ 1.96 & \textbf{23} \\
SVM        & 3.49 $\pm$ 1.43 & 19.98 $\pm$ 5.05 & 7 & 6.23 $\pm$ 1.74 & 150.13 $\pm$ 2.60 & 3 & 3.99 $\pm$ 1.25 & \textbf{180.58 $\pm$ 2.78} & 2 \\
RankNet    & 3.65 $\pm$ 1.48 & 20.96 $\pm$ 5.22 & 2 & 6.26 $\pm$ 1.75 & 142.13 $\pm$ 2.64 & 1 & 4.11 $\pm$ 1.28 & 203.49 $\pm$ 2.66 & 0 \\
L2C        & 3.65 $\pm$ 1.50 & 21.24 $\pm$ 5.47 & 1 & 6.20 $\pm$ 1.90 & 138.03 $\pm$ 2.79 & 4 & 4.04 $\pm$ 1.27 & 184.31 $\pm$ 2.77 & 1 \\
TreeCL    & \textbf{3.43 $\pm$ 1.49} & \textbf{19.25 $\pm$ 5.07} & \textbf{21} & \textbf{5.28 $\pm$ 1.78} & \textbf{105.68 $\pm$ 2.50} & \textbf{37} & 3.82 $\pm$ 1.25 & 181.69 $\pm$ 2.77 & 18 \\
\hline
\end{tabular*}
\vspace{1mm} 
\end{table*}

\begin{table*}[t]
\centering
\caption{Comparison of TreeCL with baselines on real-world datasets.} 
\label{tab:results_corlat}
\tableformat
\begin{tabular*}{\textwidth}{@{\extracolsep{\fill}}l ccc  ccc@{}}
\hline
\multirow{2}{*}{Methods} & \multicolumn{3}{c}{CORLAT} & \multicolumn{3}{c}{MIK} \\
\cline{2-7}
 & Time(s) & Nodes & Solved   & Time(s) & Nodes & Solved\\
\hline
Oracle     & 3.20 $\pm$ 2.64 & 58.46 $\pm$ 16.66 & 50 & 11.70 $\pm$ 1.53 & 362.27 $\pm$ 19.89 & 18\\
Estimate   & 4.86 $\pm$ 4.04 & \textbf{98.05 $\pm$ 28.59} & 48 & \textbf{13.44 $\pm$ 1.39} & 618.58 $\pm$ 12.63 & 18  \\
SCIP       & \textbf{4.09 $\pm$ 3.48} & 109.47 $\pm$ 29.51 & \textbf{49} & 15.79 $\pm$ 1.59 & 629.40 $\pm$ 13.39 & 18\\
SVM        & 10.26 $\pm$ 7.53 & 188.32 $\pm$ 42.44 & 46 & 15.37 $\pm$ 1.58 & 597.06 $\pm$ 15.68 & 18\\
RankNet    & 9.60 $\pm$ 8.14 & 198.15 $\pm$ 51.20 & 43 & 17.01 $\pm$ 1.72 & 741.52 $\pm$ 16.05 & 18 \\
L2C        & 25.15 $\pm$ 15.36 & 156.34 $\pm$ 33.50 & 42 & 22.36 $\pm$ 1.76 & 601.55 $\pm$ 13.94 & 18\\
TreeCL    & 7.07 $\pm$ 4.32  & 120.82 $\pm$ 25.67  & \textbf{49}  & 16.43 $\pm$ 1.46 & \textbf{581.89 $\pm$ 12.88} & 18\\
\hline
\multicolumn{7}{l}{\textit{Note:} Time(s) and Nodes are computed on the intersection of instances solved by all methods.}
\end{tabular*}
\vspace{1mm}
\end{table*}

The results support the value of structural supervision, while showing that the gains vary by problem family. On CORLAT, TreeCL solves 49 of 50 instances, tying SCIP and exceeding the other learning-based methods (Table~\ref{tab:results_corlat}). On the instances solved by all methods, it explores fewer nodes than the learning-based baselines on both CORLAT and MIK, but its inference cost increases wall-clock time relative to heuristic methods. Further analyses are in Appendix~\ref{add_results}.

TreeCL-aug is trained with 10\% recorded data and 90\% label-preserving augmentations. Appendix~\ref{app_aug_test} compares it with fully supervised baselines; it remains competitive and achieves the most wins on FCMCNF and GISP.
\subsection{Transfer Results}
Table~\ref{tab:results3} evaluates TreeCL on larger instances than those used in training. It achieves the lowest solve time among non-oracle methods on FCMCNF and MAXSAT, with 19 and 44 wins, respectively. On GISP, SCIP remains faster, while TreeCL is the fastest learning-based method.
\begin{table*}[!t]
\centering
\caption{Comparison of TreeCL with baselines on transfer data.}
\label{tab:results3}
\tableformat
\begin{tabular*}{\textwidth}{@{\extracolsep{\fill}}l ccc ccc ccc@{}}
\hline
\multirow{2}{*}{Methods} & \multicolumn{3}{c}{FCMCNF} & \multicolumn{3}{c}{MAXSAT} & \multicolumn{3}{c}{GISP} \\
\cline{2-10}
& Time (s) & Nodes & Wins & Time (s) & Nodes & Wins & Time (s) & Nodes & Wins \\
\hline
Oracle   & 16.13 $\pm$ 1.72 & 74.59 $\pm$ 4.46 & - & 7.40 $\pm$ 1.49 & 160.33 $\pm$ 2.00 & - & 18.21 $\pm$ 1.53 & 1062.20 $\pm$ 1.81 & - \\
Estimate & 19.14 $\pm$ 1.93 & 122.37 $\pm$ 5.14 & 8 & 9.97 $\pm$ 1.55 & 247.01 $\pm$ 1.84 & 0 & 20.26 $\pm$ 1.68 & 1434.95 $\pm$ 1.84 & 1 \\
SCIP     & 21.28 $\pm$ 1.84 & 178.45 $\pm$ 4.30 & 8 & 10.75 $\pm$ 1.34 & 170.92 $\pm$ 1.66 & 1 & \textbf{15.64 $\pm$ 1.48} & 1533.48 $\pm$ 1.85 & \textbf{37} \\
SVM      & 18.30 $\pm$ 1.84 & 132.77 $\pm$ 4.73 & 12 & 8.80 $\pm$ 1.60 & 225.32 $\pm$ 2.06 & 2 & 18.53 $\pm$ 1.51 & 1221.79 $\pm$ 1.69 & 4 \\
RankNet  & 19.76 $\pm$ 2.00 & \textbf{112.60 $\pm$ 5.50} & 3 & 9.50 $\pm$ 1.57 & 238.33 $\pm$ 2.11 & 1 & 18.89 $\pm$ 1.52 & 1215.05 $\pm$ 1.73 & 0 \\
L2C      & 19.91 $\pm$ 1.90 & 120.17 $\pm$ 4.94 & 0 & 9.31 $\pm$ 1.70 & 233.10 $\pm$ 2.23 & 2 & 18.80 $\pm$ 1.52 & 1196.42 $\pm$ 1.75 & 0 \\
TreeCL  & \textbf{18.19 $\pm$ 1.84} & 114.16 $\pm$ 4.57 & \textbf{19} & \textbf{7.04 $\pm$ 1.49} & \textbf{155.93 $\pm$ 2.02} & \textbf{44} & 17.31 $\pm$ 1.51 & \textbf{1194.70 $\pm$ 1.72} & 8 \\
\hline
\end{tabular*}
\vspace{1mm}
\end{table*}

On FCMCNF, RankNet explores slightly fewer nodes than TreeCL but solves more slowly. This illustrates that search-tree size alone does not determine wall-clock performance.

Appendix~\ref{app_aug_transfer} reports TreeCL-aug on larger transfer instances. Despite using only 10\% recorded training data, it remains competitive with fully supervised learning-based baselines, particularly on GISP.
\subsection{Ablations}
Table~\ref{tab:results6} compares TreeCL trained on all recorded data, TreeCL-10\% trained on one tenth, and TreeCL-aug trained on one tenth plus label-preserving augmentations.

TreeCL-aug reduces both solve time and node count relative to TreeCL-10\% on all three benchmarks. On GISP, it also achieves more wins than full-data TreeCL (28 versus 20) and a slightly lower mean solve time. On MAXSAT, full-data TreeCL remains strongest, indicating that augmentation does not fully replace recorded supervision.

\begin{table*}[t]
\centering
\caption{Ablation study on test sets.} 
\label{tab:results6}
\tableformat
\begin{tabular*}{\textwidth}{@{\extracolsep{\fill}}l ccc ccc ccc@{}}
\hline
\multirow{2}{*}{Methods} & \multicolumn{3}{c}{FCMCNF} & \multicolumn{3}{c}{MAXSAT} & \multicolumn{3}{c}{GISP} \\
\cline{2-10}
& Time (s) & Nodes & Wins & Time (s) & Nodes & Wins & Time (s) & Nodes & Wins \\
\hline
TreeCL-10\%   & 3.76 $\pm$ 1.51 & 26.76 $\pm$ 5.72 & 9 & 6.83 $\pm$ 1.73 & 175.38 $\pm$ 2.41 & 6 & 4.50 $\pm$ 1.24 & 286.83 $\pm$ 2.22 & 2 \\
TreeCL-aug  & 3.49 $\pm$ 1.52 & 21.23 $\pm$ 5.38 & \textbf{23} & 6.58 $\pm$ 1.79 & 132.94 $\pm$ 2.64 & 5 & \textbf{3.77 $\pm$ 1.24} & 206.67 $\pm$ 2.46 & \textbf{28} \\
TreeCL      & \textbf{3.43 $\pm$ 1.49} & \textbf{19.25 $\pm$ 5.07} & 18 & \textbf{5.28 $\pm$ 1.78} & \textbf{105.68 $\pm$ 2.50} & \textbf{39} & 3.82 $\pm$ 1.25 & \textbf{181.69 $\pm$ 2.77} & 20 \\
\hline
\end{tabular*}
\vspace{1mm}
\end{table*}

Transfer-set ablations in Appendix~\ref{app_transfer_ablation} show that augmentation improves over training on 10\% of the original data alone.
Further analyses of imitation accuracy, temperature sensitivity, and optimality gaps are provided in Appendix~\ref{add_results}.

\section{Conclusion}\label{sec_conclusion}
This paper has studied learning-based node selection in branch-and-bound for mixed-integer linear programming. We argue that the BnB tree structure provides relational signals that are under-utilized by node-centric scoring formulations. Based on an optimal-path consistency property, we have proposed TreeCL, a tree-aware contrastive learning framework that learns node representations by pulling on-path nodes closer to their ancestors while separating off-path nodes in the embedding space. We have also introduced a branching-sequence-based augmentation strategy to improve sample efficiency and robustness.

Experiments on multiple MILP benchmarks demonstrated that TreeCL reduces the number of explored nodes and improves solving time compared with strong heuristic and learning-based baselines, and exhibits better transfer to larger instances. Future work includes designing richer tree-context encoders, extending the contrastive signal to incorporate incumbent updates and pruning dynamics, and combining the learned node selection rule with complementary learned components such as branching and pruning.

\Needspace{12\baselineskip}
\section*{Funding}

This work was supported by the National Natural Science Foundation of China (NSFC) under Grant Nos. 72401122 and 61761136008; the Guangdong Basic and Applied Basic Research Foundation under Grant Nos. 2024A1515\allowbreak{}012241 and 2021A1515110024; the Shenzhen Municipal Fundamental Research Program under Grant No. JCYJ20200109141235597; the Shenzhen Peacock Plan under Grant No. KQTD2016112514355531; and the Program for Guangdong Introducing Innovative and Entrepreneurial Teams under Grant No. 2017ZT07X386. The funders had no role in the study design, data collection, analysis or interpretation of data, preparation of the manuscript, or the decision to submit this work for publication.

\section*{Declaration of generative AI and AI-assisted technologies in the manuscript preparation process}

During the preparation of this work, the authors used ChatGPT (OpenAI) to assist with language refinement, readability improvement, and the organization of manuscript content. After using this tool, the authors carefully reviewed and edited the manuscript as needed and take full responsibility for the content of the published article.

\clearpage
\bibliographystyle{plainnat}
\bibliography{refs}

@article{floudas2005mixed,
  title={Mixed integer linear programming in process scheduling: Modeling, algorithms, and applications},
  author={Floudas, Christodoulos A and Lin, Xiaoxia},
  journal={Annals of Operations Research},
  volume={139},
  pages={131--162},
  year={2005},
  publisher={Springer}
}

@article{ren2010milp,
  title={A MILP model for integrated plan and evaluation of distributed energy systems},
  author={Ren, Hongbo and Gao, Weijun},
  journal={Applied Energy},
  volume={87},
  number={3},
  pages={1001--1014},
  year={2010},
  publisher={Elsevier}
}

@book{paschos2014applications,
  title={Applications of combinatorial optimization},
  author={Paschos, Vangelis Th},
  year={2014},
  //publisher={John Wiley \& Sons}
}

@inproceedings{he2014learning,
  title={Learning to search in branch-and-bound algorithms},
  author={He, He and Daum{\'e} III, Hal and Eisner, Jason},
  booktitle={Advances in Neural Information Processing Systems},
  pages={3293--3301},
  year={2014}
}

@article{song2018learning,
  title={Learning to search via retrospective imitation},
  author={Song, Jialin and Lanka, Ravi and Zhao, Albert and Bhatnagar, Aadyot and Yue, Yisong and Ono, Masahiro},
  journal={arXiv preprint arXiv:1804.00846},
  year={2018}
}

@inproceedings{labassi2022learning,
  title={Learning to compare nodes in branch and bound with graph neural networks},
  author={Labassi, Abdel Ghani and Ch{\'e}telat, Didier and Lodi, Andrea},
  booktitle={Advances in Neural Information Processing Systems},
  pages={32000--32010},
  year={2022}
}

@inproceedings{zhanglearning,
  title={Learning to Select Nodes in Branch and Bound with Sufficient Tree Representation},
  author={Zhang, Sijia and Zeng, Shuli and Li, Shaoang and Wu, Feng and Li, Xiangyang},
  booktitle={International Conference on Learning Representations},
  year={2025}
}

@article{mattick2023reinforcement,
  title={Reinforcement Learning for Node Selection in Branch-and-Bound},
  author={Mattick, Alexander Julian and Mutschler, Christopher},
  journal={Transactions on Machine Learning Research},
  year={2024}
}

@misc{liu2026deepbound,
  title={Designing faster mixed integer linear programming algorithm via learning the optimal path},
  author={Liu, Ruizhi and Xu, Liming and Huang, Xulin and Sui, Jingyan and Ding, Shizhe and Xia, Boyang and Yu, Chungong and Bu, Dongbo},
  year={2026},
  eprint={2601.16056},
  archivePrefix={arXiv},
  primaryClass={cs.AI},
  url={https://arxiv.org/abs/2601.16056}
}

@article{scavuzzo2024survey,
  title={Machine learning augmented branch and bound for mixed integer linear programming},
  author={Scavuzzo, Lara and Aardal, Karen and Lodi, Andrea and Yorke-Smith, Neil},
  journal={Mathematical Programming},
  year={2024},
  doi={10.1007/s10107-024-02130-y}
}

@article{yilmaz2021study,
  title={A Study of Learning Search Approximation in Mixed Integer Branch and Bound: Node Selection in SCIP},
  author={Yilmaz, Kaan and Yorke-Smith, Neil},
  journal={AI},
  volume={2},
  number={2},
  pages={150--178},
  year={2021},
  doi={10.3390/ai2020010}
}

@inproceedings{khalil2022mipgnn,
  title={MIP-GNN: A Data-Driven Framework for Guiding Combinatorial Solvers},
  author={Khalil, Elias B. and Morris, Christopher and Lodi, Andrea},
  booktitle={Proceedings of the AAAI Conference on Artificial Intelligence},
  volume={36},
  number={9},
  pages={10219--10227},
  year={2022},
  doi={10.1609/aaai.v36i9.21262}
}

@article{canturk2024scalable,
  title={Scalable Primal Heuristics Using Graph Neural Networks for Combinatorial Optimization},
  author={Cant{\"u}rk, Furkan and Varol, Taha and Aydo{\u{g}}an, Reyhan and {\"O}zener, Okan {\"O}rsan},
  journal={Journal of Artificial Intelligence Research},
  volume={80},
  pages={327--376},
  year={2024},
  doi={10.1613/JAIR.1.14972}
}

@article{du2025learning,
  title={Learning efficient branch-and-bound for solving Mixed Integer Linear Programs},
  author={Du, Shuhan and Tong, Junbo and Fan, Wenhui},
  journal={Applied Soft Computing},
  volume={172},
  pages={112863},
  year={2025},
  doi={10.1016/j.asoc.2025.112863}
}

@article{sciandra2026graph,
  title={Graph convolutional branch and bound},
  author={Sciandra, Lorenzo and Esposito, Roberto and Grosso, Andrea and Sacerdote, Laura and Zucca, Cristina},
  journal={European Journal of Operational Research},
  volume={334},
  number={3},
  pages={798--809},
  year={2026},
  doi={10.1016/j.ejor.2026.03.036}
}

@inproceedings{liu2024dso4ns,
  title={Deep Symbolic Optimization for Combinatorial Optimization: Accelerating Node Selection by Discovering Potential Heuristics},
  author={Liu, Hongyu and Liu, Haoyang and Kuang, Yufei and Wang, Jie and Li, Bin},
  booktitle={Proceedings of the Genetic and Evolutionary Computation Conference Companion},
  pages={2067--2075},
  year={2024},
  doi={10.1145/3638530.3664128}
}

@article{achterberg2007constraint,
  title={Constraint integer programming},
  author={Achterberg, Tobias},
  year={2007}
}

@inproceedings{he2020momentum,
  title={Momentum Contrast for Unsupervised Visual Representation Learning},
  author={He, Kaiming and Fan, Haoqi and Wu, Yuxin and Xie, Saining and Girshick, Ross},
  booktitle={IEEE/CVF Conference on Computer Vision and Pattern Recognition},
  pages={9726--9735},
  year={2020},
  //organization={IEEE}
}

@inproceedings{chen2020simple,
  title={A simple framework for contrastive learning of visual representations},
  author={Chen, Ting and Kornblith, Simon and Norouzi, Mohammad and Hinton, Geoffrey},
  booktitle={International Conference on Machine Learning},
  pages={1597--1607},
  year={2020},
  address={},
  //organization={PMLR}
}

@inproceedings{you2020graph,
  title={Graph contrastive learning with augmentations},
  author={You, Yuning and Chen, Tianlong and Sui, Yongduo and Chen, Ting and Wang, Zhangyang and Shen, Yang},
  booktitle={Advances in Neural Information Processing Systems},
  pages={5812--5823},
  year={2020}
}

@inproceedings{tong2021directed,
  title={Directed graph contrastive learning},
  author={Tong, Zekun and Liang, Yuxuan and Ding, Henghui and Dai, Yongxing and Li, Xinke and Wang, Changhu},
  booktitle={Advances in Neural Information Processing Systems},
  pages={19580--19593},
  year={2021}
}

@article{mulamba2020contrastive,
  title={Contrastive losses and solution caching for predict-and-optimize},
  author={Mulamba, Maxime and Mandi, Jayanta and Diligenti, Michelangelo and Lombardi, Michele and Bucarey, Victor and Guns, Tias},
  journal={arXiv preprint arXiv:2011.05354},
  year={2020}
}

@inproceedings{duan2022augment,
  title={Augment with care: Contrastive learning for combinatorial problems},
  author={Duan, Haonan and Vaezipoor, Pashootan and Paulus, Max B and Ruan, Yangjun and Maddison, Chris},
  booktitle={International Conference on Machine Learning},
  pages={5627--5642},
  year={2022},
  //organization={PMLR}
}

@inproceedings{huang2023searching,
  title={Searching large neighborhoods for integer linear programs with contrastive learning},
  author={Huang, Taoan and Ferber, Aaron M and Tian, Yuandong and Dilkina, Bistra and Steiner, Benoit},
  booktitle={International Conference on Machine Learning},
  pages={13869--13890},
  year={2023},
  //organization={PMLR}
}

@article{benichou1971experiments,
  title={Experiments in mixed-integer linear programming},
  author={B{\'e}nichou, Michel and Gauthier, Jean-Michel and Girodet, Paul and Hentges, Gerard and Ribi{\`e}re, Gerard and Vincent, Olivier},
  journal={Mathematical Programming},
  volume={1},
  pages={76--94},
  year={1971},
  publisher={Springer}
}

@article{forrest1974practical,
  title={Practical solution of large mixed integer programming problems with UMPIRE},
  author={Forrest, JJH and Hirst, JPH and Tomlin, JOHN A},
  journal={Management Science},
  volume={20},
  number={5},
  pages={736--773},
  year={1974},
  publisher={INFORMS}
}

@article{hart1968formal,
  title={A formal basis for the heuristic determination of minimum cost paths},
  author={Hart, Peter E and Nilsson, Nils J and Raphael, Bertram},
  journal={IEEE Transactions on Systems Science and Cybernetics},
  volume={4},
  number={2},
  pages={100--107},
  year={1968},
  publisher={IEEE}
}

@article{dakin1965tree,
  title={A tree-search algorithm for mixed integer programming problems},
  author={Dakin, Robert J},
  journal={The Computer Journal},
  volume={8},
  number={3},
  pages={250--255},
  year={1965},
  publisher={Oxford University Press}
}

@inproceedings{ross2011reduction,
  title={A reduction of imitation learning and structured prediction to no-regret online learning},
  author={Ross, St{\'e}phane and Gordon, Geoffrey and Bagnell, Drew},
  booktitle={Proceedings of the fourteenth international conference on artificial intelligence and statistics},
  pages={627--635},
  year={2011},
  //organization={JMLR Workshop and Conference Proceedings}
}

@inproceedings{gasse2019exact,
  title={Exact combinatorial optimization with graph convolutional neural networks},
  author={Gasse, Maxime and Ch{\'e}telat, Didier and Ferroni, Nicola and Charlin, Laurent and Lodi, Andrea},
  booktitle={Advances in Neural Information Processing Systems},
  pages={15580--15592},
  year={2019}
}

@article{hewitt2010combining,
  title={Combining exact and heuristic approaches for the capacitated fixed-charge network flow problem},
  author={Hewitt, Mike and Nemhauser, George L and Savelsbergh, Martin WP},
  journal={INFORMS Journal on Computing},
  volume={22},
  number={2},
  pages={314--325},
  year={2010},
  publisher={INFORMS}
}

@article{ansotegui2017wpm3,
  title={WPM3: an (in) complete algorithm for weighted partial MaxSAT},
  author={Ans{\'o}tegui, Carlos and Gab{\`a}s, Joel},
  journal={Artificial Intelligence},
  volume={250},
  pages={37--57},
  year={2017},
  publisher={Elsevier}
}

@article{colombi2017generalized,
  title={The generalized independent set problem: Polyhedral analysis and solution approaches},
  author={Colombi, Marco and Mansini, Renata and Savelsbergh, Martin},
  journal={European Journal of Operational Research},
  volume={260},
  number={1},
  pages={41--55},
  year={2017},
  publisher={Elsevier}
}

@article{diederik2014adam,
  title={Adam: A method for stochastic optimization},
  author={Kingma, Diederik P and Ba, Jimmy},
  journal={arXiv preprint arXiv:1412.6980},
  year={2014}
}

@article{bengio2021machine,
  title={Machine learning for combinatorial optimization: a methodological tour d'horizon},
  author={Bengio, Yoshua and Lodi, Andrea and Prouvost, Antoine},
  journal={European Journal of Operational Research},
  volume={290},
  number={2},
  pages={405--421},
  year={2021},
  publisher={Elsevier}
}

@inproceedings{scavuzzo2022learning,
  title={Learning to branch with tree MDPs},
  author={Scavuzzo, Lara and Chen, Feng Yang and Ch{\'e}telat, Didier and Gasse, Maxime and Lodi, Andrea and Yorke-Smith, Neil and Aardal, Karen},
  booktitle={Advances in Neural Information Processing Systems},
  pages={18514--18526},
  year={2022}
}

@article{oord2018representation,
  title={Representation learning with contrastive predictive coding},
  author={Oord, Aaron van den and Li, Yazhe and Vinyals, Oriol},
  journal={arXiv preprint arXiv:1807.03748},
  year={2018}
}

@inproceedings{chmiela2021learning,
  title={Learning to schedule heuristics in branch and bound},
  author={Chmiela, Antonia and Khalil, Elias B and Gleixner, Ambros and Lodi, Andrea and Pokutta, Sebastian},
  booktitle={Advances in Neural Information Processing Systems},
  pages={24235--24246},
  year={2021}
}

@inproceedings{bejar2009generating,
  title={Generating hard instances for MaxSAT},
  author={B{\'e}jar, Ram{\'o}n and Cabiscol, Alba and Many{\`a}, Felip and Planes, Jordi},
  booktitle={2009 39th International Symposium on Multiple-Valued Logic},
  pages={191--195},
  year={2009},
  //organization={IEEE}
}

@inproceedings{achterberg2008constraint,
  title={Constraint integer programming: A new approach to integrate CP and MIP},
  author={Achterberg, Tobias and Berthold, Timo and Koch, Thorsten and Wolter, Kati},
  booktitle={International Conference on Integration of Artificial Intelligence and Operations Research Techniques in Constraint Programming},
  pages={6--20},
  year={2008},
  //organization={Springer}
}

@article{land1960automatic,
  title={An Automatic Method of Solving Discrete Programming Problems},
  author={Land, AH and Doig, AG},
  journal = {},
  volume={28},
  pages={497--520},
  year={1960},
  publisher={}
}

@article{gamrath2020scip,
  title={The SCIP optimization suite 7.0.},
  author={Gamrath, Gerald and Anderson, Daniel and Bestuzheva, Ksenia and Chen, Wei-Kun and Eifler, Leon and Gasse, Maxime and Gemander, Patrick and Gleixner, Ambros and Gottwald, Leona and Halbig, Katrin and others},
  journal ={},
  year={2020},
  note = {Zuse Institute Berlin}
}

@article{erdos1960evolution,
  title={On the evolution of random graphs},
  author={Erdos, Paul and R{\'e}nyi, Alfr{\'e}d and others},
  journal={Publ. math. inst. hung. acad. sci},
  volume={5},
  number={1},
  pages={17--60},
  year={1960}
}

@inproceedings{zhang2024towards,
  title={Towards imitation learning to branch for mip: A hybrid reinforcement learning based sample augmentation approach},
  author={Zhang, Changwen and Ouyang, Wenli and Yuan, Hao and Gong, Liming and Sun, Yong and Guo, Ziao and Dong, Zhichen and Yan, Junchi},
  booktitle={International Conference on Learning Representations},
  year={2024}
}

@article{yang2023online,
  title={Online knowledge distillation via mutual contrastive learning for visual recognition},
  author={Yang, Chuanguang and An, Zhulin and Zhou, Helong and Zhuang, Fuzhen and Xu, Yongjun and Zhang, Qian},
  journal={IEEE Transactions on Pattern Analysis and Machine Intelligence},
  volume={45},
  number={8},
  pages={10212--10227},
  year={2023},
  publisher={IEEE}
}

@article{wang2022molecular,
  title={Molecular contrastive learning of representations via graph neural networks},
  author={Wang, Yuyang and Wang, Jianren and Cao, Zhonglin and Barati Farimani, Amir},
  journal={Nature Machine Intelligence},
  volume={4},
  number={3},
  pages={279--287},
  year={2022},
  publisher={Nature Publishing Group UK London}
}

@article{jing2020self,
  title={Self-supervised visual feature learning with deep neural networks: A survey},
  author={Jing, Longlong and Tian, Yingli},
  journal={IEEE transactions on pattern analysis and machine intelligence},
  volume={43},
  number={11},
  pages={4037--4058},
  year={2020},
  publisher={IEEE}
}

@inproceedings{gomes2008connections,
  title={Connections in networks: A hybrid approach},
  author={Gomes, Carla P and Van Hoeve, Willem-Jan and Sabharwal, Ashish},
  booktitle={International conference on integration of artificial intelligence (AI) and operations research (OR) techniques in constraint programming},
  pages={303--307},
  year={2008},
  organization={Springer}
}

@article{atamturk2003facets,
  title={On the facets of the mixed--integer knapsack polyhedron},
  author={Atamt{\"u}rk, Alper},
  journal={Mathematical Programming},
  volume={98},
  number={1},
  pages={145--175},
  year={2003},
  publisher={Springer}
}

\clearpage
\appendix
\section{Model Architecture Details}\label{app_model}
Following prior work \citet{gasse2019exact,labassi2022learning,scavuzzo2022learning}, we represent each node as a bipartite graph $G=(E,V,C)$. Here, $E\in \mathbb{R}^{|V|\times|C|}$ encodes the connectivity between variables and constraints; an edge $(p, q)$ exists if the $p$th variable appears in the $q$th constraint, and the edge value is the coefficient $A_{q,p}$ from the constraint matrix $\textbf{A}$ in \eqref{eq:milp}. $V \in \mathbb{R}^{|V| \times d_V}$ contains variable node attributes, including type (binary, integer, continuous), objective coefficients, and bounds. $C \in \mathbb{R}^{|C| \times d_C}$ contains constraint node attributes, including constraint type ($\leq, =, \geq$) and right-hand side value. 

With the bipartite graph representation $G=(E,V,C)$, we encode each node using the encoder $\phi_\theta$. In $\phi_\theta$, the raw graph representation is first mapped into a latent space using three multi-layer perceptrons (MLPs):
\begin{equation}
\mathbf{E} = \text{MLP}_E (E), \quad
\mathbf{V} = \text{MLP}_V (V), \quad
\mathbf{C} = \text{MLP}_C (C),
\end{equation}
where \(\mathbf{E} \in \mathbb{R}^{|C| \times |V|}\), \(\mathbf{V} \in \mathbb{R}^{|V| \times d}\), and \(\mathbf{C} \in \mathbb{R}^{|C| \times d}\) are the edge, variable, and constraint embeddings, respectively.

Then, a GNN is applied, in which each layer alternates between updating constraint and variable embeddings. The update rule is defined as
\begin{equation}
\begin{split}
\mathbf{C}' &= \sigma\left(\mathbf{W_1} \mathbf{C} + \mathbf{W_2} \sum_{p \in \mathcal{N}(q)} \mathbf{E}_{q,p} \cdot \mathbf{V}_p \right), \\
\mathbf{V}' &= \sigma\left(\mathbf{W_1} \mathbf{V} + \mathbf{W_2} \sum_{q \in \mathcal{N}(p)} \mathbf{E}_{q,p} \cdot \mathbf{C}_q \right),
\end{split}
\end{equation}
where $\mathbf{W_1}, \mathbf{W_2} \in \mathbb{R}^{d \times d}$ are shared learnable weights, $\sigma$ is a nonlinear activation, $\mathcal{N}(q)$ denotes the set of variables connected to the $q$th constraint, and $\mathcal{N}(p)$ denotes the set of constraints connected to the $p$th variable.

Finally, average pooling is applied over the variable embeddings
\begin{equation}
\mathbf{v}_{\text{avg}} = \frac{1}{|\mathcal{V}|} \sum_{p=1}^{|\mathcal{V}|} \mathbf{V}'_p,
\end{equation}
where \( \mathbf{v}_{\text{avg}} \in \mathbb{R}^{d} \) is the final embedding of the node. As constraint information has been integrated into \(\mathbf{V}'\), no additional aggregation is needed.

\section{Benchmark Details}\label{app_benchmarks}
We evaluate TreeCL on three widely-used NP-hard MILP benchmarks, following the experimental setup of \citet{labassi2022learning}. Each benchmark contains training instances, held-out instances for testing imitation accuracy and solver performance, and larger transfer instances. The training and in-distribution test instances share the same size distribution. The benchmarks are:
\begin{itemize}
    \item Fixed charge multicommodity network flow (FCMCNF) \citep{hewitt2010combining}: generated using \citep{chmiela2021learning}'s code. We use instances with \(20\) nodes and \(30\) commodities for training and in-distribution testing, and \(30\) nodes and \(45\) commodities for transfer.
    \item Maximum satisfiability (MAXSAT) \citep{ansotegui2017wpm3}: generated via the method in \citep{bejar2009generating}. Numbers of nodes in training and in-distribution test instances are sampled from \([60,70]\), and transfer instances from \([80,100]\).    
    \item Generalized independent set (GISP) \citep{colombi2017generalized}: generated using \citep{chmiela2021learning}'s code. Numbers of nodes in training and in-distribution test instances are sampled from \([60,70]\), and transfer instances from \([70,80]\).
\end{itemize}
All above problems rely on an underlying graph structure, generated by Erd\H{o}s--R\'{e}nyi random graphs \citep{erdos1960evolution}. The edge probability is \(0.33\) for FCMCNF, and \(0.6\) for MAXSAT and GISP. 

In addition, we also evaluate on two real-world datasets:
\begin{itemize}
    \item CORLAT \citep{gomes2008connections}: a real-world dataset for constructing a wildlife corridor for grizzly bears in the Northern Rockies region.
    \item MIK \citep{atamturk2003facets}: a set of MILP problems with knapsack constraints.
\end{itemize}
Table~\ref{tab:dataset_stats} summarizes the statistics of the MILPs used in the experiments, including the number of instances and average problem sizes in terms of binary, integer, and continuous variables, as well as constraints.
\begin{table}[H]
\centering
\caption{Statistics of MILP problem instances.} 
\label{tab:dataset_stats}
\tableformat
\begin{tabular*}{\textwidth}{@{\extracolsep{\fill}}l cc cc cc c c@{}}
\hline
\multirow{2}{*}{Metric} & \multicolumn{2}{c}{FCMCNF} & \multicolumn{2}{c}{MAXSAT} & \multicolumn{2}{c}{GISP} & CORLAT & MIK \\
\cline{2-9}
       & Test & Transfer & Test & Transfer & Test & Transfer & Test & Test \\
\hline
Avg Binary      & 64.48 & 115.20 & 1426.00 & 1722.92 & 64.80 & 90.80 & 100.00 & 75.00 \\
Avg Integer     & 0.00 & 0.00 & 0.00 & 0.00 & 0.00 & 0.00 & 0.00 & 300.00 \\
Avg Continuous  & 1418.56 & 3456.00 & 0.00 & 0.00 & 623.66 & 1229.84 & 366.00 & 11.67 \\
Avg Constraints & 394.48 & 715.20 & 1361.16 & 1647.92 & 1247.66 & 2458.70 & 484.92 & 311.67 \\
Num Instances   & 50 & 50 & 50 & 50 & 50 & 50 & 50 & 18 \\
\hline
\end{tabular*}
\end{table}

\section{Augmentation Results}\label{app_aug_test}
Table~\ref{tab:results2} evaluates the effectiveness of our data augmentation strategy under limited expert supervision. Specifically, TreeCL-aug is trained on only 10\% of the real data and 90\% synthetic data, while all baselines are trained on 100\% real data. Despite using far less supervision, TreeCL-aug achieves competitive performance across all benchmarks, outperforming most heuristic and learning-based baselines on FCMCNF and GISP, and close to the best-performing methods on MAXSAT. Notably, TreeCL-aug achieves 19 wins on FCMCNF and GISP, surpassing or matching fully supervised approaches. These results highlight the effectiveness of our augmentation strategy in addressing data scarcity, enabling the model to maintain low solve times and compact BnB trees even with limited oracle guidance. More broadly, this suggests that our method benefits not merely from more data, but from informative structural perturbations guided by optimality transitivity. The ability to generalize from synthetic data further supports the claim that TreeCL captures the intrinsic structure of the BnB process, rather than overfitting to raw feature-label patterns.

\begin{table}[H]
\centering
\caption{Comparison of TreeCL-aug with baselines on standard test data.} 
\label{tab:results2}
\tableformat
\begin{tabular*}{\textwidth}{@{\extracolsep{\fill}}l ccc ccc ccc@{}}
\hline
\multirow{2}{*}{Methods} & \multicolumn{3}{c}{FCMCNF} & \multicolumn{3}{c}{MAXSAT} & \multicolumn{3}{c}{GISP} \\
\cline{2-10}
& Time (s) & Nodes & Wins & Time (s) & Nodes & Wins & Time (s) & Nodes & Wins \\
\hline
Oracle       & 3.38 $\pm$ 1.42 & 14.99 $\pm$ 4.13 & - & 5.28 $\pm$ 1.72 & 102.16 $\pm$ 2.48 & - & 3.68 $\pm$ 1.25 & 98.00 $\pm$ 3.29 & - \\
Estimate     & 3.60 $\pm$ 1.48 & 21.40 $\pm$ 5.32 & 8 & 6.87 $\pm$ 1.69 & 176.58 $\pm$ 2.33 & 6 & 4.02 $\pm$ 1.25 & 218.06 $\pm$ 2.47 & 6 \\
SCIP         & 4.04 $\pm$ 1.44 & 40.74 $\pm$ 4.57 & 11 & 7.99 $\pm$ 1.48 & 147.09 $\pm$ 1.96 & 3 & 3.82 $\pm$ 1.19 & 184.27 $\pm$ 1.96 & 18 \\
SVM          & \textbf{3.49 $\pm$ 1.43} & \textbf{19.98 $\pm$ 5.05} & 9 & 6.23 $\pm$ 1.74 & 150.13 $\pm$ 2.60 & 12 & 3.99 $\pm$ 1.25 & \textbf{180.58 $\pm$ 2.78} & 3 \\
RankNet      & 3.65 $\pm$ 1.48 & 20.96 $\pm$ 5.22 & 2 & 6.26 $\pm$ 1.75 & 142.13 $\pm$ 2.64 & 7 & 4.11 $\pm$ 1.28 & 203.49 $\pm$ 2.66 & 2 \\
L2C          & 3.65 $\pm$ 1.50 & 21.24 $\pm$ 5.47 & 1 & \textbf{6.20 $\pm$ 1.90} & 138.03 $\pm$ 2.79 & \textbf{18} & 4.04 $\pm$ 1.27 & 184.31 $\pm$ 2.77 & 2 \\
TreeCL-aug  & 3.49 $\pm$ 1.52 & 21.23 $\pm$ 5.38 & \textbf{19} & 6.58 $\pm$ 1.79 & \textbf{132.94 $\pm$ 2.64} & 4 & \textbf{3.77 $\pm$ 1.24} & 206.67 $\pm$ 2.46 & \textbf{19} \\
\hline
\end{tabular*}
\vspace{1mm}
\end{table}

\subsection{Transfer Results with Limited Supervision}\label{app_aug_transfer}
To further assess the generalization capability of our method under limited data, we evaluate TreeCL-aug, trained with only 10\% real data and 90\% augmented data, on the transfer sets. Table~\ref{tab:results4} presents the results. Despite with only 10\% supervision, TreeCL-aug achieves strong performance across all benchmarks, demonstrating its ability to generalize to larger and more complex instances.

\begin{table}[H]
\centering
\caption{Comparison of TreeCL-aug with baselines on transfer data.} 
\label{tab:results4}
\tableformat
\begin{tabular*}{\textwidth}{@{\extracolsep{\fill}}l ccc ccc ccc@{}}
\hline
\multirow{2}{*}{Methods} & \multicolumn{3}{c}{FCMCNF} & \multicolumn{3}{c}{MAXSAT} & \multicolumn{3}{c}{GISP} \\
\cline{2-10}
& Time (s) & Nodes & Wins & Time (s) & Nodes & Wins & Time (s) & Nodes & Wins \\
\hline
Oracle       & 16.13 $\pm$ 1.72 & 74.59 $\pm$ 4.46 & - & 7.40 $\pm$ 1.49 & 160.33 $\pm$ 2.00 & - & 18.21 $\pm$ 1.53 & 1062.20 $\pm$ 1.81 & - \\
Estimate     & 19.14 $\pm$ 1.93 & 122.37 $\pm$ 5.14 & 8 & 9.97 $\pm$ 1.55 & 247.01 $\pm$ 1.84 & 9 & 20.26 $\pm$ 1.68 & 1434.95 $\pm$ 1.84 & 1 \\
SCIP         & 21.28 $\pm$ 1.84 & 178.45 $\pm$ 4.30 & 10 & 10.75 $\pm$ 1.34 & \textbf{170.92 $\pm$ 1.66} & 5 & \textbf{15.64 $\pm$ 1.48} & 1533.48 $\pm$ 1.85 & \textbf{37} \\
SVM          & \textbf{18.30 $\pm$ 1.84} & 132.77 $\pm$ 4.73 & \textbf{13} & \textbf{8.80 $\pm$ 1.60} & 225.32 $\pm$ 2.06 & 11 & 18.53 $\pm$ 1.51 & 1221.79 $\pm$ 1.69 & 4 \\
RankNet      & 19.76 $\pm$ 2.00 & \textbf{112.60 $\pm$ 5.50} & 3 & 9.50 $\pm$ 1.57 & 238.33 $\pm$ 2.11 & 3 & 18.89 $\pm$ 1.52 & 1215.05 $\pm$ 1.73 & 0 \\
L2C          & 19.91 $\pm$ 1.90 & 120.17 $\pm$ 4.94 & 4 & 9.31 $\pm$ 1.70 & 233.10 $\pm$ 2.23 & 8 & 18.80 $\pm$ 1.52 & 1196.42 $\pm$ 1.75 & 0 \\
TreeCL-aug  & 19.59 $\pm$ 2.08 & 124.96 $\pm$ 5.19 & 12 & 8.87 $\pm$ 1.63 & 207.66 $\pm$ 2.09 & \textbf{14} & 17.17 $\pm$ 1.51 & \textbf{1182.28 $\pm$ 1.72} & 8 \\
\hline
\end{tabular*}
\vspace{1mm}
\end{table}

On GISP, TreeCL-aug achieves the lowest solve time and node count among the learning-based methods in Table~\ref{tab:results4}. On MAXSAT, it records the most wins among the methods compared in that table. On FCMCNF, RankNet explores fewer nodes than TreeCL-aug (112.60 versus 124.96) but solves more slowly (19.76 versus 19.59 seconds). Thus, a smaller search tree does not necessarily imply a shorter solve time.

In summary, the results demonstrate that our data augmentation strategy not only reduces dependence on expert-labeled data, but also improves model generalization by exposing the learner to a wider range of decision structures. This leads to more effective node selection, better scaling to large instances, and stronger resilience to distribution shifts.

\subsection{Transfer-Set Ablation}\label{app_transfer_ablation}
Table~\ref{tab:results7} reports the ablation results on the transfer sets. Across all benchmarks, the augmented model (TreeCL-aug) significantly outperforms TreeCL-10\%, achieving lower solving times and fewer explored nodes. In GISP, for instance, TreeCL-aug reduces the node count from 1323.70 to 1182.28 and improves the solve time by over 3 seconds. These results confirm that the augmentation strategy not only improves in-distribution generalization, but also strengthens the model's ability to handle out-of-distribution, larger-scale problems.

Although the fully trained model (TreeCL) achieves the best performance overall, TreeCL-aug remains competitive, especially on GISP, where its solve time (17.17s) even slightly improves over TreeCL (17.31s). This observation suggests that data augmentation may inject structural diversity into training, which helps the model generalize better to complex or underrepresented structures. Moreover, the win counts show that TreeCL-aug closes much of the gap with the fully trained TreeCL (e.g., 15 vs. 29 wins on GISP), while substantially outperforming TreeCL-10\% (6 wins). This demonstrates that effective augmentation can compensate for the lack of labeled data, yielding a scalable and generalizable node selection policy without requiring full supervision.

In summary, these results highlight that our augmentation strategy not only enhances performance but also promotes generalization to unseen problems, which is key for practical deployment where labeled data is limited.

\begin{table}[H]
\centering
\caption{Ablation study on transfer sets.} 
\label{tab:results7}
\tableformat
\begin{tabular*}{\textwidth}{@{\extracolsep{\fill}}l ccc ccc ccc@{}}
\hline
\multirow{2}{*}{Methods} & \multicolumn{3}{c}{FCMCNF} & \multicolumn{3}{c}{MAXSAT} & \multicolumn{3}{c}{GISP} \\
\cline{2-10}
& Time (s) & Nodes & Wins & Time (s) & Nodes & Wins & Time (s) & Nodes & Wins \\
\hline
TreeCL-10\%   & 21.22 $\pm$ 1.92 & 166.66 $\pm$ 4.40 & 10 & 8.93 $\pm$ 1.55 & 209.23 $\pm$ 2.10 & 5 & 20.62 $\pm$ 1.52 & 1323.70 $\pm$ 1.68 & 6 \\
TreeCL-aug  & 19.59 $\pm$ 2.08 & 124.96 $\pm$ 5.19 & 14 & 8.87 $\pm$ 1.63 & 207.66 $\pm$ 2.09 & 10 & \textbf{17.17 $\pm$ 1.51} & \textbf{1182.28 $\pm$ 1.72} & 15 \\
TreeCL      & \textbf{18.19 $\pm$ 1.84} & \textbf{114.16 $\pm$ 4.57} & \textbf{26} & \textbf{7.04 $\pm$ 1.49} & \textbf{155.93 $\pm$ 2.02} & \textbf{35} & 17.31 $\pm$ 1.51 & 1194.70 $\pm$ 1.72 & \textbf{29} \\
\hline
\end{tabular*}
\vspace{1mm}
\end{table}

\section{Additional Results}\label{add_results}
We report imitation accuracy on held-out test instances in Table~\ref{tab:accurary}. This measures how often each method selects the same node as the diving Oracle after training. While RankNet and L2C achieve high imitation accuracy, Table~\ref{tab:results_test} shows inferior search performance. This indicates that they can generalize in mimicking Oracle decisions, yet node-wise modeling does not translate such imitation into effective search. In comparison, TreeCL achieves both high accuracy and strong performance in terms of effectiveness and efficiency. These results confirm that modeling optimal-path consistency signals, rather than fitting feature-label correlations, leads to more effective and generalizable models. 
\begin{table}[H]
\centering
\caption{Imitation accuracy on held-out test instances.} 
\label{tab:accurary}
\tableformat
\begin{tabular*}{\textwidth}{@{\extracolsep{\fill}}l ccc cc@{}}
\hline
Methods & FCMCNF & MAXSAT & GISP & CORLAT & MIK \\
\hline
SVM     & 0.926  & 0.934  & 0.965 & 0.973  & 0.862 \\
RankNet & 0.976  & 0.959  & 0.978 & 0.994  & 0.954 \\
L2C     & 0.945  & 0.960  & 0.978 & 0.999  & 0.856 \\
TreeCL & 0.951  & 0.987  & 0.971 & 0.996  & 0.907 \\
\hline
\end{tabular*}
\end{table}

We examine the effect of the InfoNCE temperature in Table~\ref{tab:results_temperature}. Accuracy is measured on the held-out imitation-accuracy test triplets, whereas Nodes is measured on the separate solver-performance test instances.
\begin{table}[H]
\centering
\caption{Test-set imitation accuracy (Acc) and node counts of TreeCL under different temperature values (\(\tau\)); the two metrics use separate test sets.}
\label{tab:results_temperature}
\tableformat
\begin{tabular*}{\textwidth}{@{\extracolsep{\fill}}l c r c r c r@{}}
\hline
\multirow{2}{*}{$\tau$}  & \multicolumn{2}{c}{FCMCNF} & \multicolumn{2}{c}{MAXSAT} & \multicolumn{2}{c}{GISP} \\
\cline{2-7}
& Acc & Nodes & Acc & Nodes & Acc & Nodes \\
\hline
0.03 & 0.951 & 21.51 $\pm$ 5.65 & 0.985 & 110.82 $\pm$ 2.52 & 0.978 & 176.68 $\pm$ 2.72 \\
0.05 & 0.950 & 18.99 $\pm$ 5.54 & 0.983 & 105.77 $\pm$ 2.41 & 0.985 & 226.31 $\pm$ 2.54 \\
0.07 & 0.951 & 19.25 $\pm$ 5.07 & 0.987 & 105.68 $\pm$ 2.50 & 0.971 & 181.69 $\pm$ 2.77 \\
0.10 & 0.943 & 20.71 $\pm$ 5.49 & 0.984 & 106.86 $\pm$ 2.51 & 0.965 & 202.98 $\pm$ 2.74 \\
\hline
\end{tabular*}
\end{table}

FCMCNF and MAXSAT remain stable across the tested values, while GISP is more sensitive to \(\tau\). No temperature dominates on every benchmark. We therefore use \(\tau=0.07\) as a competitive default in the main experiments.

\begin{figure}[H]
    \centering
    \captionsetup[subfloat]{font=footnotesize}

    \subfloat[FCMCNF]{\includegraphics[width=0.32\textwidth]{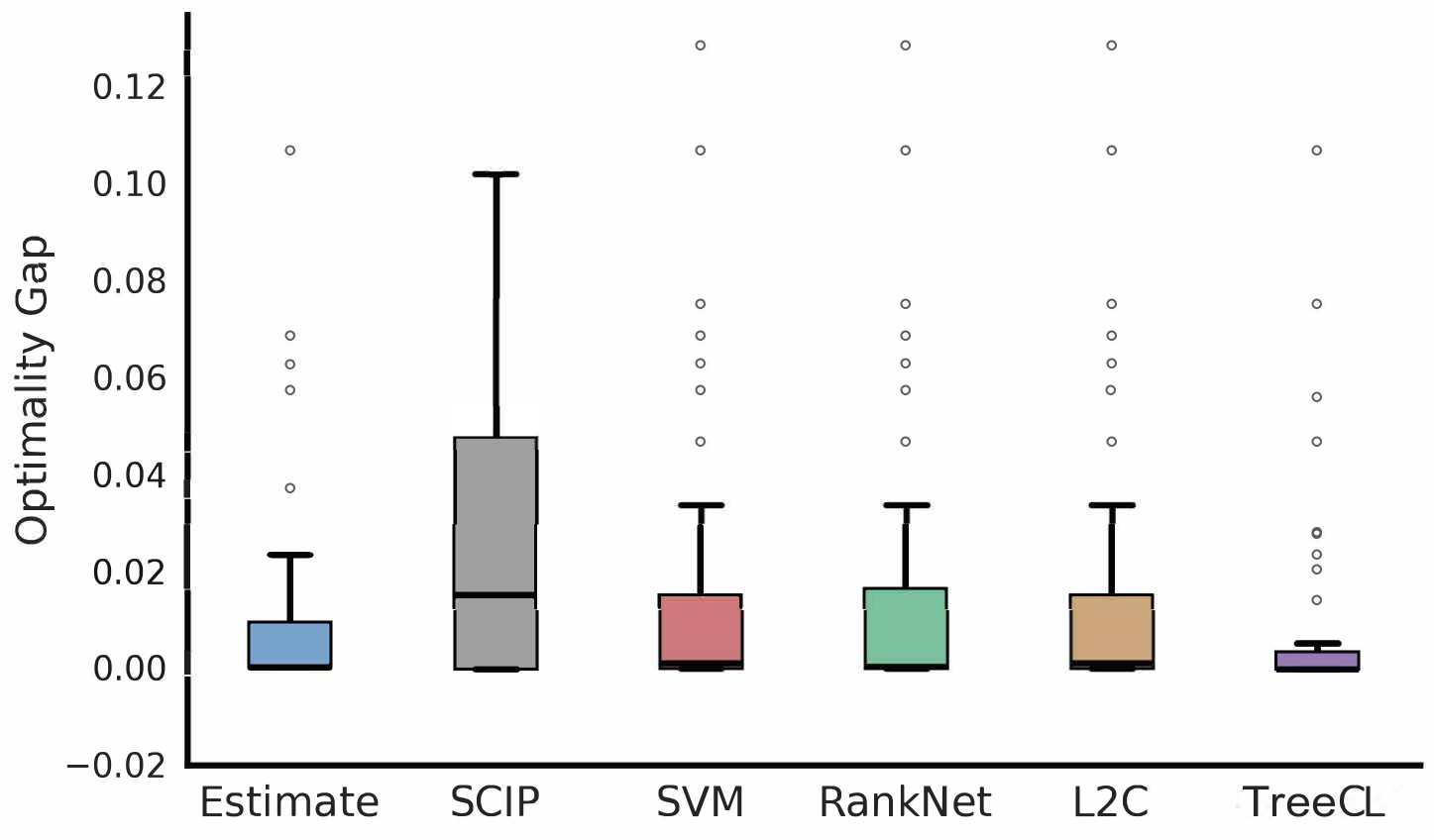}}
    \hfill
    \subfloat[MAXSAT]{\includegraphics[width=0.32\textwidth]{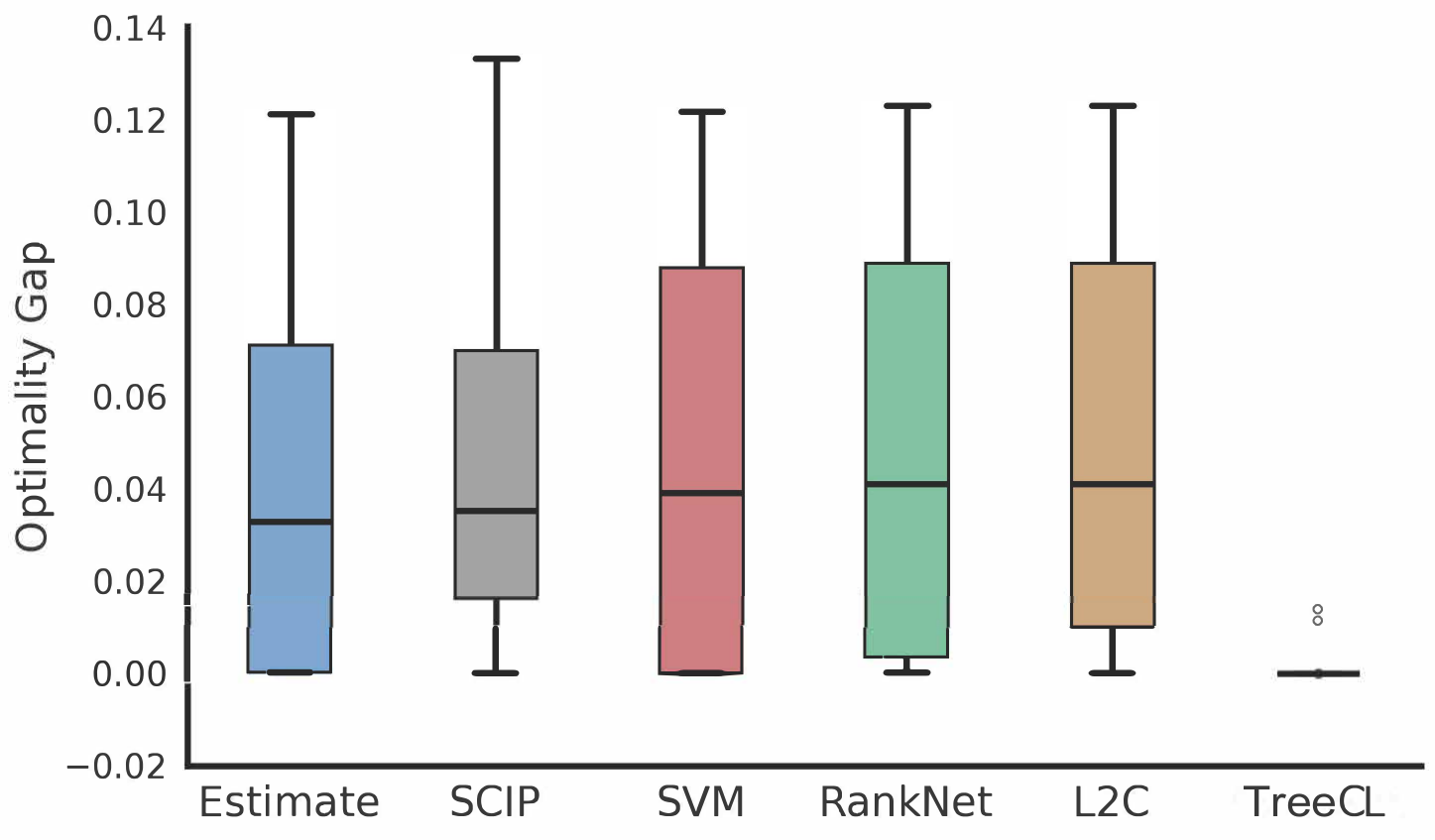}}
    \hfill
    \subfloat[GISP]{\includegraphics[width=0.32\textwidth]{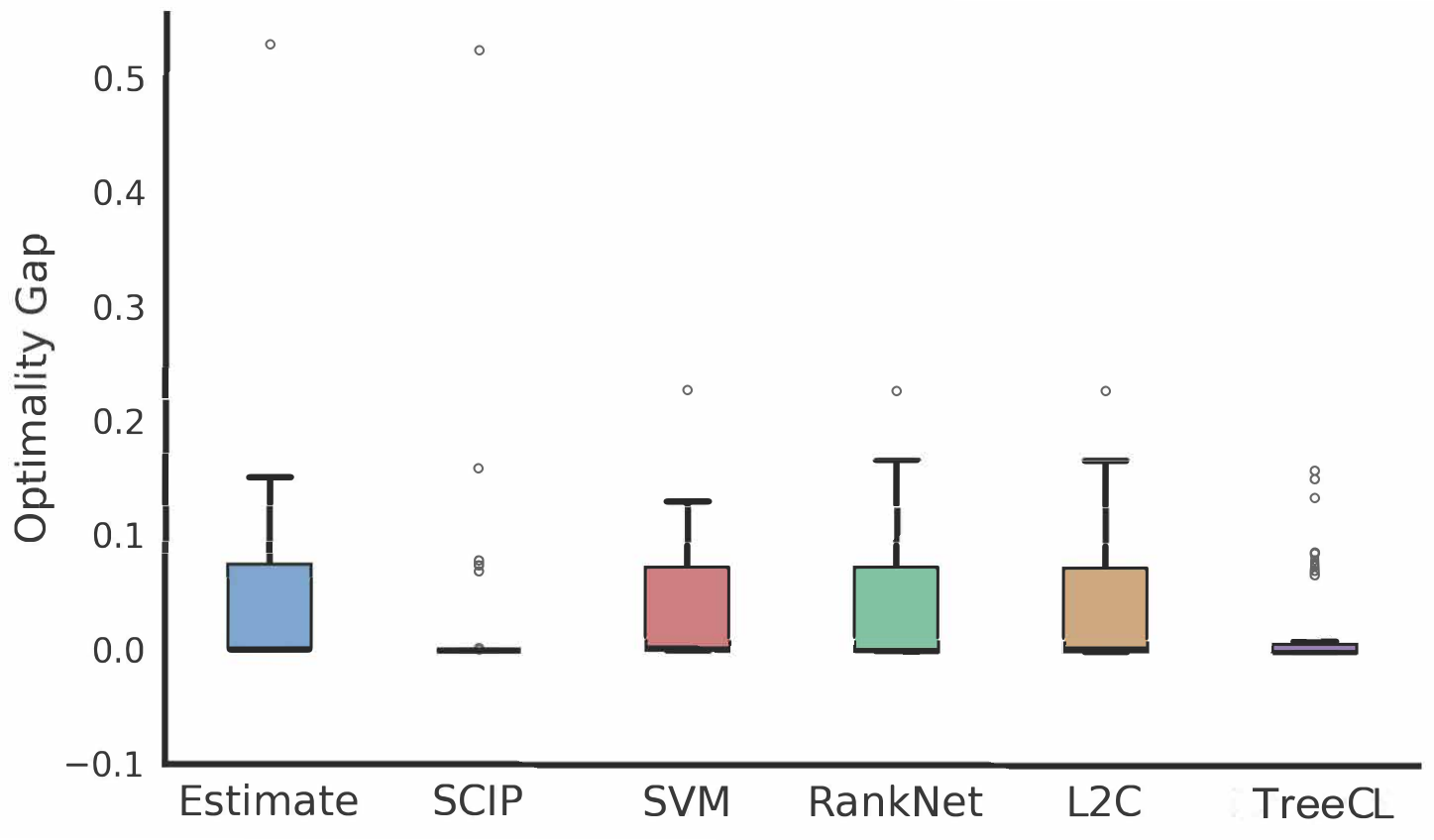}}

    \vspace{-5pt}
    \caption{Optimality gap across benchmark problems over Test sets.}
    \label{fig:boxplot}
\end{figure}

We further report the mean optimality gap of each method, which measures the relative difference between the best-found feasible solution and the optimal one. As a standard indicator of solution quality and convergence, a smaller gap implies that the method converges faster and achieves better performance within the time limit. As shown in Figure~\ref{fig:boxplot}, TreeCL consistently achieves smaller optimality gaps across benchmarks, highlighting its superior convergence efficiency and solution quality compared to all baselines.

\end{document}